\pdfoutput=1
\documentclass[conference]{IEEEtran}
\usepackage{times}
\usepackage[numbers,sort&compress]{natbib}
\usepackage{amsmath,amssymb,graphicx,booktabs,array}
\graphicspath{{figures/}{archive/figures-old/}} %
\usepackage{tikz}
\usetikzlibrary{arrows.meta,positioning}
\usepackage{balance}
\usepackage[hidelinks]{hyperref}
\usepackage{capt-of}  
\usepackage{comment}

\hypersetup{pdftitle={Swim-out-of-Sim: Precise and Robust Underwater Manipulation with Sim-to-Real Controller},pdfauthor={Juhyun Jung, Hao Li, Max Du, Jaden Clark, Keunjae Kwak, Joshua Citron, Shuran Song, Mark Cutkosky},pdfsubject={Free-floating underwater manipulation}}

\title{Swim-out-of-Sim: Precise and Robust Underwater Manipulation with Sim-to-Real Controller} 

\author{\IEEEauthorblockN{Juhyun Jung\textsuperscript{1,*}, Hao Li\textsuperscript{1,*}, Max Du\textsuperscript{1}, Jaden Clark\textsuperscript{1}, Keunjae Kwak\textsuperscript{2}, Joshua Citron\textsuperscript{1}, Shuran Song\textsuperscript{1}, Mark Cutkosky\textsuperscript{1}}
\IEEEauthorblockA{\textsuperscript{1}Stanford University \quad \textsuperscript{2}University of Maryland, College Park\\
\textsuperscript{*}Equal contribution}}

\makeatletter
\g@addto@macro\@maketitle{
  \setcounter{figure}{0}
  \centering
  \includegraphics[width=\textwidth]{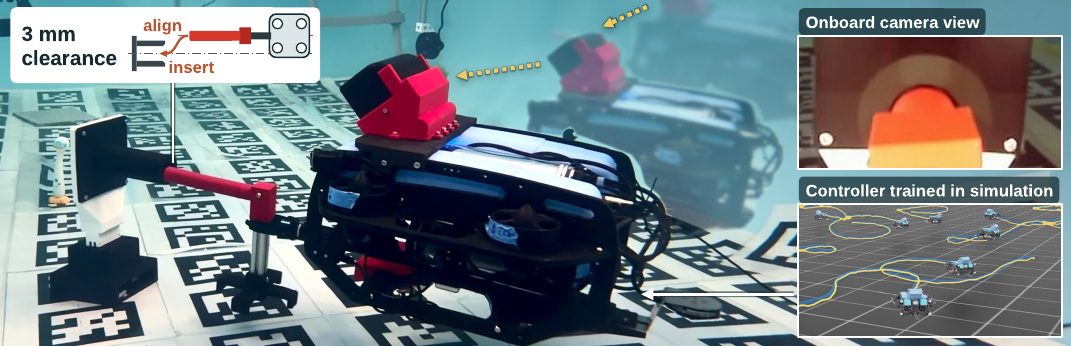}
  \captionof{figure}{Precise insertion with a free-floating ROV. The gripper is fixed to the body, so the whole vehicle must steer the peg into a socket with 3\,mm clearance. Insets: an onboard camera view of the peg at the socket, and a schematic of the task: the peg must be aligned with the socket axis to enter. The tracking controller is trained in simulation with a CFD-fitted drag model.}
  \label{fig:teaser}
  \vspace{-0.5em}
}
\makeatother    

\begin{document}
\maketitle
\begin{abstract}
Precise manipulation with a free-floating underwater vehicle needs a policy that decides where the end-effector should go and a controller that moves the vehicle there against currents and drag; prior work provides one or the other. We combine a UMI-style policy trained only on land demonstrations with an RL controller trained only in simulation, which tracks the policy's end-effector trajectories on a real ROV; neither uses in-water data. The simulator's drag model is a neural surrogate fitted to CFD simulations of our vehicle. We hypothesize that hydrodynamics can be confined to the low-level controller, so that a policy trained only on land transfers, and that tight tolerances under changing conditions need a drag model fitted to the vehicle. In preliminary peg-in-hole trials at 3\,mm clearance with the same policy, the RL controller completes nearly every insertion in still water and remains the most successful under flow and with a changed peg mass. MPC comes close only in still water, and PID fails, as do RL controllers trained with generic drag models.
\end{abstract}
\begin{figure*}[t]
  \centering
  \includegraphics[width=\textwidth]{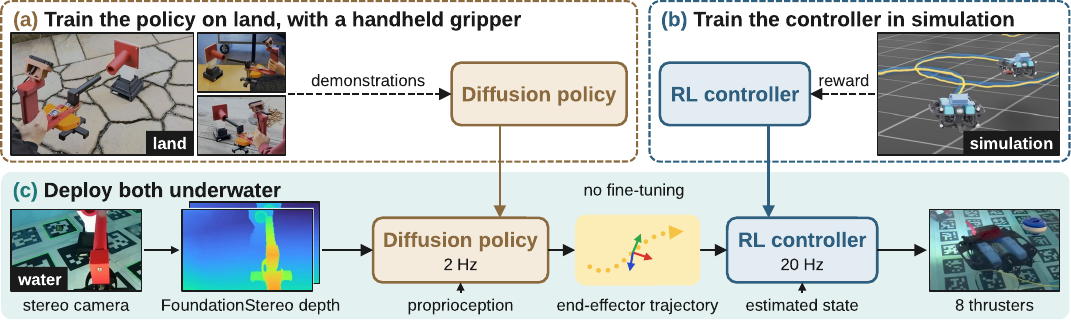}
  \caption{Training and deployment. (a) The diffusion policy is trained on land demonstrations recorded with a handheld gripper against different backgrounds. (b) The RL controller is trained in simulation (Fig.~\ref{fig:cfd}). Neither uses in-water data. (c) Underwater, without fine-tuning, the policy predicts an end-effector trajectory from depth and proprioception at 2\,Hz, and the controller tracks it at 20\,Hz by commanding the eight thrusters. }
  \label{fig:pipeline}
\end{figure*}
\section{Introduction}
Underwater manipulation underpins ocean infrastructure
maintenance and environmental sampling---for example, attaching a sensor module to a moored buoy, retrieving samples, or opening a container on the seafloor. Automating them requires two capabilities at once: a \emph{general} policy that decides how to manipulate a given object, and a \emph{precise} controller that makes a free-floating vehicle execute that decision against currents, thruster nonlinearities, and noisy, delayed state estimates.

Existing learning-based approaches provide one of these capabilities but not both. On the control side, recent work trains controllers for thruster-driven vehicles with RL in parallel simulation and transfers them zero-shot to hardware~\cite{cai2025learningtoswim, fosso2025sim2swim, sufan2025swim4real, roche2026coral}. These controllers track a given reference, but two gaps remain for manipulation. First, no policy produces the reference: each task is specified by hand-engineered waypoints or paths. Second, they have been evaluated within navigation-level tolerances (e.g., 0.2\,m and 25$^\circ$~\cite{roche2026coral}), which do not show whether a vehicle can align a peg with a socket.

On the policy side, imitation learning acquires underwater manipulation policies from demonstrations~\cite{liu2024aquabot, li2026umiunderwater}. These systems focus on grasping and rely on in-water robot data; tasks with millimeter-level tolerances, such as insertion, have not been demonstrated.

\textbf{Our framework combines the strengths of both sides.} As in UMI~\cite{chi2024umi} and its extensions~\cite{ha2024umionlegs, gupta2025umionair}, a visuomotor policy trained on handheld demonstrations collected on land outputs end-effector pose trajectories. Unlike the affordances used in prior underwater work~\cite{li2026umiunderwater}, a trajectory can express insertion, placement, and multi-step motions, so the policy is not limited to grasping. An RL controller trained in CFD-informed simulation tracks these trajectories on the vehicle.

\textbf{We hypothesize that hydrodynamics can be confined to the low-level controller.} If the controller compensates for hydrodynamic disturbances, a policy that has never been trained on in-water data completes tasks underwater, including insertion with 3\,mm clearance (Fig.~\ref{fig:teaser}). With the policy fixed, task success should then depend on the controller, and the controllers that succeed at loose clearance in still water should separate at tighter clearance, under flow, and with a changed peg mass. We further hypothesize that a controller trained only in simulation can complete these tasks on a real vehicle because its simulator uses a drag model fitted to CFD simulations of our vehicle instead of a generic drag model. Sec.~\ref{sec:experiments} describes how we test each claim and what a negative outcome would show.

\begin{figure*}[!t]
  \centering
  \includegraphics[width=\textwidth]{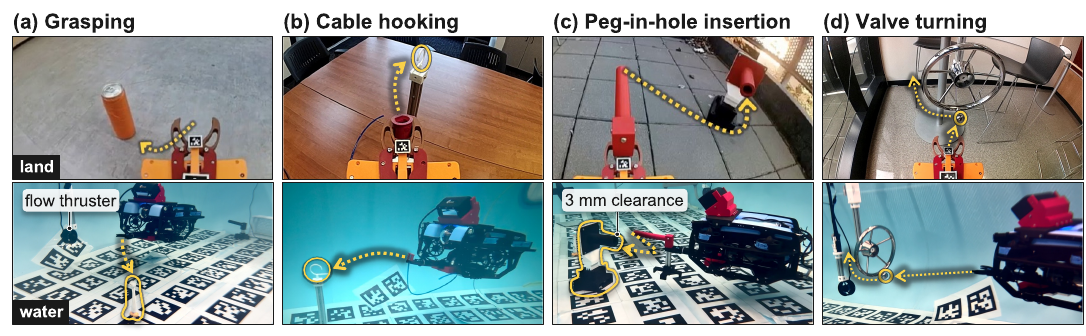}
  \caption{Tasks, as demonstrated on land with the handheld gripper (top) and as set up underwater (bottom): (a) grasping; (b) cable hooking; (c) peg-in-hole insertion with 3\,mm clearance; (d) valve turning.}
  \label{fig:task-overview}
\end{figure*}

\textbf{Tasks.} We consider four tasks drawn from practical underwater operations (Fig.~\ref{fig:task-overview}): \emph{grasping}, \emph{cable hooking}, precise \emph{peg-in-hole insertion}, and \emph{valve turning}. This submission reports insertion, also under flow from an external thruster, and grasping; the other two tasks will be reported in the final paper.

\textbf{Contributions:}
\begin{itemize}
  \item \textbf{A system for precise and general underwater manipulation:} A visuomotor policy trained on land demonstrations supplies the references that prior underwater controllers took from hand-engineered waypoints, and a simulation-trained RL controller supplies the precision that prior imitation-learned systems lacked. Neither component uses in-water training data.
  \item \textbf{A simulation-trained controller precise enough for manipulation:} The controller commands eight thrusters directly and is trained with CFD-fitted drag and on delayed, noisy state estimates. In preliminary trials, it completes peg-in-hole insertion with 3\,mm clearance in 9 of 10 attempts, whereas controllers trained with two simpler drag models complete none.
  \item \textbf{A hypothesis-driven evaluation of where precision comes from:} The same policy is executed with RL, MPC, and PID controllers at two clearances, under flow, and with a changed peg mass, and RL controllers are trained with three drag models.  The results lead to conclusions about what considerations are most important for robust precision
  (Table~\ref{tab:results}).
\end{itemize}

\begin{figure*}[!t]
  \centering
  \includegraphics[width=\textwidth]{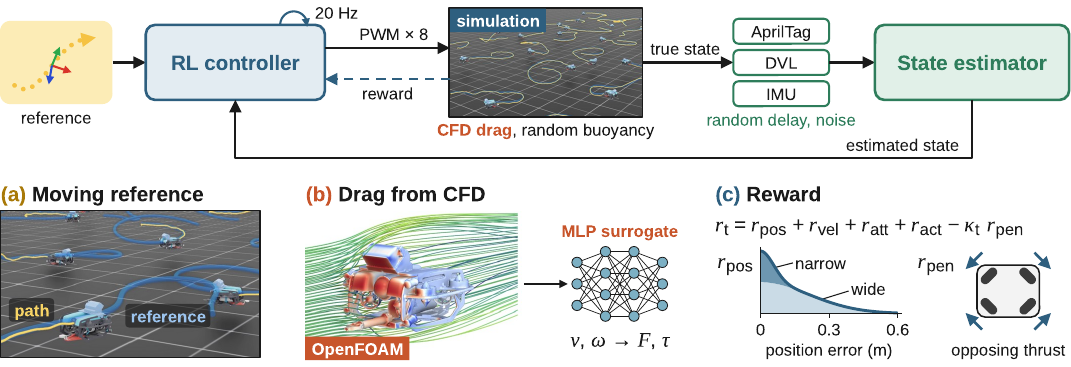}
    \caption{Training the low-level controller in simulation. Simulated AprilTag, DVL, and IMU measurements pass through the state estimator of the real system, with randomized timing, noise, and dropouts (Sec.~\ref{sec:controller}). (a) A moving reference provides a velocity feedforward. (b) An MLP surrogate fitted to CFD (Sec.~\ref{sec:cfd}) maps velocity ($v$, $\omega$) to drag force and torque ($F$, $\tau$). (c) The position reward sums a wide and a narrow kernel; the penalty includes opposing thrust, which produces no net wrench.}
  \label{fig:cfd}
\end{figure*}

\section{Related Work}

\subsection{Underwater Manipulation} Learned underwater manipulation policies have relied on in-water data. AquaBot~\cite{liu2024aquabot} trains a visuomotor policy on teleoperated in-water demonstrations and improves it through self-learning, and Embodied at Sea~\cite{perezhaiek2026embodied} trains multi-task policies for a free-floating ROV on such demonstrations and executes them through the vehicle's autopilot. UMI-Underwater~\cite{li2026umiunderwater} learns grasp affordances from on-land handheld demonstrations but trains its action policy on in-water episodes that the robot collects over 15 hours; it reports that its PID controller overshoots and names improved low-level control as a remedy. Our system uses no in-water robot data and addresses tasks beyond grasping, including insertion.

\subsection{Policies from Handheld Demonstrations} UMI~\cite{chi2024umi} trains visuomotor policies on demonstrations collected with a handheld gripper and represents actions as end-effector trajectories that do not depend on the robot, so deploying one on a mobile platform requires a controller that tracks these trajectories. UMI on Legs~\cite{ha2024umionlegs} trains a whole-body controller with RL in simulation for a legged manipulator, and UMI-on-Air~\cite{gupta2025umionair} uses model predictive control for an aerial manipulator and guides the diffusion sampling of the policy with the gradient of its tracking cost. We keep the same division between policy and controller; as in UMI on Legs, we train the controller in simulation, and unlike UMI-on-Air, we do not modify the policy at deployment. Underwater, the transfer of such a controller depends on how the simulator models hydrodynamic forces~\cite{roche2026coral}.

\subsection{Low-Level Control of Underwater Vehicles} PID controllers on small underwater vehicles often need re-tuning when the payload or configuration changes~\cite{cai2025learningtoswim, fosso2025sim2swim}, and model predictive control relies on a dynamics model whose parametric uncertainty must be compensated~\cite{hu2024dobmpc}. Recent work instead learns low-level controllers with RL in parallel simulation and transfers them zero-shot to hardware~\cite{cai2025learningtoswim, fosso2025sim2swim, sufan2025swim4real}. Their simulators use simplified~\cite{cai2025learningtoswim, fosso2025sim2swim} or geometry-based~\cite{sufan2025swim4real} drag models, or parameters identified for the stock BlueROV2~\cite{vonbenzon2022benchmark} with domain randomization~\cite{yao2026aquaorbit, chu2025marinegym}, so drag remains a major source of the sim-to-real gap; CORL-AUV~\cite{roche2026coral} narrows it by distilling steady-state CFD simulations into neural surrogate drag models. Our vehicle carries a stereo camera and a gripper, which change its geometry and mass distribution, so we likewise obtain its drag from CFD. Unlike these navigation controllers, ours tracks trajectories produced by a learned manipulation policy in tasks with millimeter-level clearance.

\section{Approach}
\subsection{Problem Statement}

We consider manipulation with a free-floating ROV whose gripper is fixed to its body. The vehicle has no manipulator arm, so it positions the end-effector by moving its whole body, against drag and with noisy, delayed state estimates. Our goal is to teach this vehicle a new task using only demonstrations that a person collects on land with a handheld gripper, without in-water robot data or teleoperation. Such a demonstration records where the gripper should go but nothing about how a free-floating body gets there in water, so a policy trained on it cannot learn to compensate for hydrodynamic forces.

We therefore decompose the problem into two components that meet at a single interface, an end-effector trajectory (Fig.~\ref{fig:pipeline}). A high-level policy, trained on the on-land demonstrations, maps depth images to end-effector trajectories (Sec.~\ref{sec:policy}), and a low-level controller, trained with RL in CFD-informed simulation (Sec.~\ref{sec:cfd}), tracks them with the vehicle (Sec.~\ref{sec:controller}). The policy never sees the dynamics of the vehicle, and the controller never sees the task; the two are trained independently and composed at deployment without fine-tuning.

\subsection{Policy from On-Land Demonstrations}
\label{sec:policy}
The high-level policy maps visual observations to end-effector trajectories and is trained only on demonstrations collected on land, following UMI~\cite{chi2024umi}. We collect them with the UMI-Aquatic handheld gripper of UMI-Underwater~\cite{li2026umiunderwater}, modified to match the camera-to-gripper geometry of our ROV, so observations and actions are defined in the same end-effector frame at training and deployment. The policies are trained on 181 demonstrations (47\,min) for insertion and 130 (18\,min) for grasping, recorded against different backgrounds (Fig.~\ref{fig:pipeline}(a)) so that the policy does not rely on the scene around the task objects. The policy uses depth as its only visual input, following UMI-Underwater~\cite{li2026umiunderwater}, which reports that RGB models trained on land transfer poorly to underwater images because of differences in lighting and color, whereas depth transfers. That work predicts depth from a single RGB image; we instead estimate it from a stereo pair with FoundationStereo~\cite{wen2025foundationstereo}, which gives dense depth maps where the depth output of the camera itself has many invalid pixels.

The policy is a diffusion policy~\cite{chi2023diffusionpolicy}. Its input is a history of two depth maps and proprioception; the depth maps are encoded by a pretrained CLIP ViT-B/16, and a U-Net denoiser predicts a sequence of 16 actions. Each action is an end-effector position and yaw, relative to the end-effector position at the time of observation, and a gripper state, five dimensions in total. At deployment, FoundationStereo runs at 15\,Hz and the policy at 2\,Hz, and each prediction spans 1.0\,s. Predictions are time-stamped at their observation, so the controller skips the roughly 0.3\,s that has already elapsed when one arrives and follows roughly the next 0.5\,s, blending into each new prediction over 0.4\,s. The predicted trajectory carries no information about the vehicle or its dynamics, and all controllers accept the same reference format, so the policy stays fixed across the comparison in Sec.~\ref{sec:experiments}.

\subsection{RL Low-Level Controller}
\label{sec:controller}
We train the low-level controller with RL to track the trajectories of the high-level policy. At each control step, it takes the current reference pose and velocity and the estimated vehicle state, and outputs a PWM command for each of the eight thrusters at 20\,Hz, replacing both the feedback controller and the thrust allocation of the autopilot. Our formulation builds on Cai \emph{et al.}~\cite{cai2025learningtoswim}, who train a policy that regulates the vehicle to a commanded 6-DoF pose, with four main changes: the controller tracks a time-varying reference with velocity feedforward, its simulator uses hydrodynamic forces obtained from CFD (Sec.~\ref{sec:cfd}), the sensing and state estimation pipeline of the real vehicle is simulated during training, and the reward accounts for the redundancy of eight thrusters. The observation contains the tracking errors, the reference velocity, the estimated velocities, and the previous action, stacked over the last four steps so that the controller can infer unobserved quantities such as actuator and sensor delays.

At deployment, the end-effector poses from the policy are converted to vehicle poses through the fixed transform between the body and the gripper, so that the gripper rather than the hull follows the commanded path; they are resampled, limited in speed, and interpolated at the control rate. During training, references are stationary or move at up to 0.12\,m/s along lines, arcs, and random smooth curves. In half of the training episodes, the vehicle is subject to a uniform horizontal current with a random heading and a constant speed between $0.02$ and $0.1\,\text{m/s}$, which enters the simulation through the velocity of the vehicle relative to the water and is observed only by the critic.

The reward is computed from the true simulator state and has the form
\begin{equation}
r_t = r_{\mathrm{pos}} + r_{\mathrm{vel}} + r_{\mathrm{att}} + r_{\mathrm{act}} - \kappa_t\, r_{\mathrm{pen}}.
\end{equation}
The first three terms reward small position, velocity, and attitude errors through kernels $g_\sigma(e) = \exp(-e^2/\sigma^2)$. For position, we sum a wide and a narrow kernel ($\sigma$ of 0.30 and 0.08\,m horizontally), so that the reward has a gradient both far from the reference and within the last few centimeters. $r_{\mathrm{act}}$ rewards small actions and small changes between consecutive actions. $r_{\mathrm{pen}}$, whose weight $\kappa_t$ is ramped up early in training, penalizes thruster current, high roll and pitch rates, and the component of the action in the null space of the thrust allocation matrix, which produces no net wrench and only consumes power.

Following~\cite{cai2025learningtoswim}, we randomize only the hydrostatic parameters of the dynamics: the center of buoyancy is shifted by up to 3\,cm and the displaced volume by up to $\pm 1.2$\,L, about $\pm 11.7$\,N of net buoyancy. The sensing pipeline, in contrast, is randomized broadly. We simulate the measurements of each sensor: position and yaw from AprilTags~\cite{olson2011apriltag} on the tank floor, attitude and angular rate from the autopilot, and velocity from the DVL, with randomized delay and noise and with the dropouts and outliers observed on the real sensors, and we run the state estimator of the real system inside every simulated environment. The actor is a multilayer perceptron with two hidden layers of 64 units, and the critic additionally receives privileged simulator state~\cite{pinto2018asymmetric}. We train with PPO~\cite{ppo} in 2048 parallel environments, which takes about 35 minutes on one GPU.

\subsection{CFD-Informed Simulation}
\label{sec:cfd}
To model the hydrodynamic forces on our modified BlueROV2, we run steady-state RANS simulations of the full vehicle geometry in OpenFOAM~\cite{weller1998tensorial} with the $k$-$\omega$ SST turbulence model~\cite{menter1994two}, and obtain forces and moments by integrating pressure and viscous stresses over the vehicle surface. Three datasets cover translational drag (150 inflow directions on the unit sphere at 50 speeds up to $0.15\,\text{m/s}$; 7,500 operating points), rotational drag (100 rotation axes at 50 angular speeds up to $0.50\,\text{rad/s}$; 5,000 points), and combined motion (1,290 points, with the translation direction, the rotation axis, and both speeds drawn independently).

We fit a single neural surrogate to the three datasets. It maps the body-frame linear velocity relative to the water and the angular velocity to the drag force and torque. The wrench is modeled as the squared magnitude of the velocity times a coefficient that depends only on the direction of motion, and the parameterization ensures that the wrench always dissipates energy. The coefficient is predicted by an ensemble of five multilayer perceptrons with three hidden layers of 128 units. On 194 held-out combined-motion cases, the RMSE is 7.9\% in force and 13.6\% in torque relative to the RMS load. During controller training, the surrogate is evaluated at every physics step and applied to the vehicle as an external wrench.

\section{Experiments}
\label{sec:experiments}
Our experiments test the claims of the introduction as three questions, Q1 to Q3, which the evaluation plan states together with what a negative outcome would show.

\subsection{Experimental Setup}

\textbf{Platform.} All experiments use the BlueROV2 Heavy in an indoor tank measuring 4.8\,m $\times$ 2.4\,m with a water depth of 1\,m. The policy, FoundationStereo, the state estimator, and the low-level controller run on the topside computer.

\textbf{Controllers.} %
We compare the RL controller with a PID and an MPC controller. All three run at 20\,Hz and receive the same reference and the same state estimate. The PID controller uses the current reference point, as the RL controller does; its gains are designed by pole placement on a decoupled model of each axis. The MPC controller uses the reference over a 3\,s horizon and the 6-DoF model of Fossen~\cite{fossen2011handbook} with the BlueROV2 Heavy parameters of MarineGym~\cite{chu2025marinegym}; its weights are tuned by hand in the tank, and it is solved with acados~\cite{verschueren2022acados}. The baselines send a force and yaw moment to the autopilot, whose mixer allocates them to the thrusters, whereas the RL controller outputs thruster PWM directly.

\textbf{Protocol and measures.} For each task, all controllers execute the same policy checkpoint for 20 trials per condition; the preliminary results reported here are from 10. A single insertion checkpoint is used at both clearances, and it is trained only on demonstrations with the 10\,mm fixture. Clearance is diametral: the inner diameter of the socket exceeds the diameter of the peg by 10\,mm or 3\,mm. An insertion trial succeeds if the peg enters the socket within 2 minutes, and a grasping trial if the object is held and lifted within 2 minutes.

\subsection{Evaluation Plan}

\textbf{Q1: transfer.} Can a policy trained only on land, executed by the RL controller, complete tasks underwater, including insertion at 3\,mm clearance? We run all four tasks with the RL controller     and the policies trained on the on-land demonstrations, without in-water data or fine-tuning. A failure alone would not show whether the policy or the controller is at fault; Q2 attributes it by changing only the controller.

\textbf{Q2: controller.} With the policy fixed, does task success depend on the controller, and more so at tighter clearance, under flow, and with a changed peg mass? We execute the same policy checkpoint with the RL, MPC, and PID controllers under six conditions: insertion with 10\,mm and with 3\,mm clearance; insertion at 3\,mm clearance with a changed peg mass (from 307\,g to 343\,g) and with flow; and grasping without and with flow. The flow comes from an external T200 thruster placed 0.8\,m to the side of the target and run at 10\% throttle, so that it pushes the vehicle across the insertion axis. The hypothesis predicts that the controllers that succeed at 10\,mm in still water separate at 3\,mm, under flow, and with a changed peg mass; if all controllers reach the same success, the controller is not what limits the task.

\textbf{Q3: drag model.} CFD-fitted drag improved transfer in navigation within 0.2\,m~\cite{roche2026coral}; is it needed for insertion at 3\,mm? We train two further RL controllers that differ from ours only in the drag model of the simulator: the inertia-based model of MuJoCo, adopted by Cai \emph{et al.}~\cite{cai2025learningtoswim}, which replaces the vehicle by a box of equal mass and inertia, and the diagonal Fossen-type damping coefficients that MarineGym~\cite{chu2025marinegym} provides for the BlueROV2 Heavy. Both compute drag separately for each axis, so neither represents coupling between axes, and neither accounts for the camera and gripper. Both run the insertion conditions of Q2; if either succeeds as often as the full controller, the CFD model is not needed. We also run MPC with its drag terms replaced by the CFD model; if it succeeds as often as our RL controller, RL is not needed.

\subsection{Preliminary Results}

At the time of submission, the evaluation covers peg-in-hole insertion in all four conditions of Table~\ref{tab:results} and grasping in still water. With a policy trained only on land, the RL controller completed insertion in 9 of 10 trials at both 10\,mm and 3\,mm clearance. The MPC controller came close in still water (9 and 8 of 10) but completed only 4 of 10 with a changed peg mass and under flow, where the RL controller completed 7 and 6. The PID controller completed 2 of 10 at 10\,mm and none at 3\,mm, and the RL controllers trained with the two generic drag models completed none at 3\,mm. Grasping in still water succeeded in every trial with the RL and MPC controllers and in 7 of 10 with PID; the RL controllers trained with the two generic drag models completed 6 and 5.

\begin{table}[t]
\centering
\setlength{\tabcolsep}{4pt}
\caption{Successful trials with the same policy. The RL controllers differ only in the drag model: CFD surrogate, MarineGym coefficients, or MuJoCo inertia box.}
\label{tab:results}
\begin{tabular}{lccccc}
\hline
 & & & \multicolumn{3}{c}{RL; drag model} \\
\cmidrule(lr){4-6}
Condition & PID & MPC & CFD & Coeff. & Box \\
\hline
Insertion, 10\,mm clearance     & 2/10 & \textbf{9/10} & \textbf{9/10} & 0/10 & 2/10 \\
Insertion, 3\,mm clearance      & 0/10 & 8/10 & \textbf{9/10} & 0/10 & 0/10 \\
\quad with changed peg mass     & 0/10 & 4/10 & \textbf{7/10} & 0/10 & 0/10 \\
\quad with flow                 & 0/10 & 4/10 & \textbf{6/10} & 0/10 & 0/10 \\
\hline
Grasping                        & 7/10 & \textbf{10/10} & \textbf{10/10} & 6/10 & 5/10 \\
\hline
\end{tabular}
\end{table}

\section{Conclusion}
Our preliminary results indicate which controller a given tolerance requires. In grasping, every controller succeeded in at least half of the trials. For insertion at a loose tolerance, replacing PID with MPC is enough: at 10\,mm clearance, MPC and the CFD-informed RL controller succeeded equally often (Table~\ref{tab:results}). As the tolerance tightens and conditions change, MPC alone is no longer enough: at 3\,mm, it stayed close to the RL controller in still water but fell behind under flow and with a changed peg mass. RL alone is not the remedy either: trained with generic drag models, it almost never completed an insertion. MPC therefore goes part of the way, but precise manipulation under changing conditions favors an RL controller trained with a drag model of the vehicle, and these trials give a first measure of that difference.

\clearpage
\balance


\begin{thebibliography}{23}
\providecommand{\natexlab}[1]{#1}
\providecommand{\url}[1]{\texttt{#1}}
\expandafter\ifx\csname urlstyle\endcsname\relax
  \providecommand{\doi}[1]{doi: #1}\else
  \providecommand{\doi}{doi: \begingroup \urlstyle{rm}\Url}\fi

\bibitem[Cai et~al.(2025)Cai, Chang, and Girdhar]{cai2025learningtoswim}
Levi Cai, Kevin Chang, and Yogesh Girdhar.
\newblock Learning to swim: Reinforcement learning for {6-DOF} control of
  thruster-driven autonomous underwater vehicles.
\newblock In \emph{IEEE International Conference on Robotics and Automation},
  pages 11286--11293, 2025.

\bibitem[Chi et~al.(2023)Chi, Feng, Du, Xu, Cousineau, Burchfiel, and
  Song]{chi2023diffusionpolicy}
Cheng Chi, Siyuan Feng, Yilun Du, Zhenjia Xu, Eric Cousineau, Benjamin C.~M.
  Burchfiel, and Shuran Song.
\newblock Diffusion policy: Visuomotor policy learning via action diffusion.
\newblock In \emph{Proceedings of Robotics: Science and Systems}, 2023.

\bibitem[Chi et~al.(2024)Chi, Xu, Pan, Cousineau, Burchfiel, Feng, Tedrake, and
  Song]{chi2024umi}
Cheng Chi, Zhenjia Xu, Chuer Pan, Eric Cousineau, Benjamin Burchfiel, Siyuan
  Feng, Russ Tedrake, and Shuran Song.
\newblock Universal manipulation interface: In-the-wild robot teaching without
  in-the-wild robots.
\newblock In \emph{Proceedings of Robotics: Science and Systems}, 2024.

\bibitem[Chu et~al.(2025)Chu, Huang, Li, Lin, Li, Carlucho, Petillot, and
  Yang]{chu2025marinegym}
Shuguang Chu, Zebin Huang, Yutong Li, Mingwei Lin, Dejun Li, Ignacio Carlucho,
  Yvan~R. Petillot, and Canjun Yang.
\newblock {MarineGym}: A high-performance reinforcement learning platform for
  underwater robotics.
\newblock In \emph{IEEE/RSJ International Conference on Intelligent Robots and
  Systems}, pages 17146--17153, 2025.

\bibitem[Fossen(2011)]{fossen2011handbook}
Thor~I. Fossen.
\newblock \emph{Handbook of Marine Craft Hydrodynamics and Motion Control}.
\newblock John Wiley \& Sons, 2011.

\bibitem[Fosso et~al.(2025)Fosso, Amundsen, Xanthidis, and
  Ohrem]{fosso2025sim2swim}
Lauritz~Rismark Fosso, Herman~Bi{\o}rn Amundsen, Marios Xanthidis, and
  Sveinung~Johan Ohrem.
\newblock {Sim2Swim}: Zero-shot velocity control for agile {AUV} maneuvering in
  3 minutes.
\newblock \emph{arXiv preprint arXiv:2512.08656}, 2025.

\bibitem[Gupta et~al.(2026)Gupta, Guo, Ha, Pan, Cao, Lee, Scherer, Song, and
  Shi]{gupta2025umionair}
Harsh Gupta, Xiaofeng Guo, Huy Ha, Chuer Pan, Muqing Cao, Dongjae Lee,
  Sebastian Scherer, Shuran Song, and Guanya Shi.
\newblock {UMI-on-Air}: Embodiment-aware guidance for embodiment-agnostic
  visuomotor policies.
\newblock In \emph{IEEE International Conference on Robotics and Automation},
  pages 9719--9726, 2026.

\bibitem[Ha et~al.(2025)Ha, Gao, Fu, Tan, and Song]{ha2024umionlegs}
Huy Ha, Yihuai Gao, Zipeng Fu, Jie Tan, and Shuran Song.
\newblock {UMI on Legs}: Making manipulation policies mobile with
  manipulation-centric whole-body controllers.
\newblock In \emph{Proceedings of the 8th Conference on Robot Learning}, volume
  270 of \emph{Proceedings of Machine Learning Research}, pages 5254--5270,
  2025.

\bibitem[Hu et~al.(2024)Hu, Li, Jiang, Han, and Wen]{hu2024dobmpc}
Yang Hu, Boyang Li, Bailun Jiang, Jixuan Han, and Chih-Yung Wen.
\newblock Disturbance observer-based model predictive control for an unmanned
  underwater vehicle.
\newblock \emph{Journal of Marine Science and Engineering}, 12\penalty0
  (1):\penalty0 94, 2024.

\bibitem[Li et~al.(2026)Li, Chung, Goler, Zhang, Xie, Ha, Song, and
  Cutkosky]{li2026umiunderwater}
Hao Li, Long~Yin Chung, Jack Goler, Ryan Zhang, Xiaochi Xie, Huy Ha, Shuran
  Song, and Mark Cutkosky.
\newblock {UMI-Underwater}: Learning underwater manipulation without underwater
  teleoperation.
\newblock In \emph{Proceedings of Robotics: Science and Systems}, 2026.

\bibitem[Liu et~al.(2025)Liu, Ha, Hou, Song, and Vondrick]{liu2024aquabot}
Ruoshi Liu, Huy Ha, Mengxue Hou, Shuran Song, and Carl Vondrick.
\newblock Self-improving autonomous underwater manipulation.
\newblock In \emph{IEEE International Conference on Robotics and Automation},
  pages 16915--16922, 2025.

\bibitem[Menter(1994)]{menter1994two}
Florian~R. Menter.
\newblock Two-equation eddy-viscosity turbulence models for engineering
  applications.
\newblock \emph{AIAA Journal}, 32\penalty0 (8):\penalty0 1598--1605, 1994.

\bibitem[Olson(2011)]{olson2011apriltag}
Edwin Olson.
\newblock {AprilTag}: A robust and flexible visual fiducial system.
\newblock In \emph{IEEE International Conference on Robotics and Automation},
  pages 3400--3407, 2011.

\bibitem[Perez-Haiek et~al.(2026)Perez-Haiek, Macesanu, Angers, Imam, Gambin,
  and Clark]{perezhaiek2026embodied}
Greta Perez-Haiek, Luca Macesanu, Kevin Angers, Mohammed Imam, Timothy Gambin,
  and Christopher Clark.
\newblock {Embodied at Sea}: Imitation learning for multi-task underwater
  manipulation.
\newblock \emph{arXiv preprint arXiv:2610.38199}, 2026.

\bibitem[Pinto et~al.(2018)Pinto, Andrychowicz, Welinder, Zaremba, and
  Abbeel]{pinto2018asymmetric}
Lerrel Pinto, Marcin Andrychowicz, Peter Welinder, Wojciech Zaremba, and Pieter
  Abbeel.
\newblock Asymmetric actor critic for image-based robot learning.
\newblock In \emph{Proceedings of Robotics: Science and Systems}, 2018.

\bibitem[Roche et~al.(2026)Roche, Van~Mooy, McGuire, Cai, How, and
  Girdhar]{roche2026coral}
Steven Roche, Milo Van~Mooy, Nathan McGuire, Levi Cai, Jonathan~P. How, and
  Yogesh Girdhar.
\newblock {CORL-AUV}: {CFD} oriented reinforcement learning for autonomous
  underwater vehicles.
\newblock \emph{arXiv preprint arXiv:2607.09557}, 2026.

\bibitem[Schulman et~al.(2017)Schulman, Wolski, Dhariwal, Radford, and
  Klimov]{ppo}
John Schulman, Filip Wolski, Prafulla Dhariwal, Alec Radford, and Oleg Klimov.
\newblock Proximal policy optimization algorithms.
\newblock \emph{arXiv preprint arXiv:1707.06347}, 2017.

\bibitem[Suf{\'a}n and Troni(2025)]{sufan2025swim4real}
Vicente Suf{\'a}n and Giancarlo Troni.
\newblock {Swim4Real}: Deep reinforcement learning-based energy-efficient and
  agile {6-DOF} control for underwater vehicles.
\newblock \emph{IEEE Robotics and Automation Letters}, 10\penalty0
  (7):\penalty0 7326--7333, 2025.

\bibitem[Verschueren et~al.(2022)Verschueren, Frison, Kouzoupis, Frey, van
  Duijkeren, Zanelli, Novoselnik, Albin, Quirynen, and
  Diehl]{verschueren2022acados}
Robin Verschueren, Gianluca Frison, Dimitris Kouzoupis, Jonathan Frey, Niels
  van Duijkeren, Andrea Zanelli, Branimir Novoselnik, Thivaharan Albin, Rien
  Quirynen, and Moritz Diehl.
\newblock acados---a modular open-source framework for fast embedded optimal
  control.
\newblock \emph{Mathematical Programming Computation}, 14\penalty0
  (1):\penalty0 147--183, 2022.

\bibitem[von Benzon et~al.(2022)von Benzon, S{\o}rensen, Uth, Jouffroy,
  Liniger, and Pedersen]{vonbenzon2022benchmark}
Malte von Benzon, Fredrik~Fogh S{\o}rensen, Esben Uth, Jerome Jouffroy, Jesper
  Liniger, and Simon Pedersen.
\newblock An open-source benchmark simulator: Control of a {BlueROV2}
  underwater robot.
\newblock \emph{Journal of Marine Science and Engineering}, 10\penalty0
  (12):\penalty0 1898, 2022.

\bibitem[Weller et~al.(1998)Weller, Tabor, Jasak, and
  Fureby]{weller1998tensorial}
Henry~G. Weller, Gavin Tabor, Hrvoje Jasak, and Christer Fureby.
\newblock A tensorial approach to computational continuum mechanics using
  object-oriented techniques.
\newblock \emph{Computers in Physics}, 12\penalty0 (6):\penalty0 620--631,
  1998.

\bibitem[Wen et~al.(2025)Wen, Trepte, Aribido, Kautz, Gallo, and
  Birchfield]{wen2025foundationstereo}
Bowen Wen, Matthew Trepte, Joseph Aribido, Jan Kautz, Orazio Gallo, and Stan
  Birchfield.
\newblock {FoundationStereo}: Zero-shot stereo matching.
\newblock In \emph{IEEE/CVF Conference on Computer Vision and Pattern
  Recognition}, pages 5249--5260, 2025.

\bibitem[Yao et~al.(2026)Yao, Leng, Zhang, Sun, and Li]{yao2026aquaorbit}
Kanzhong Yao, Jinyi Leng, Hao Zhang, Zhe Sun, and Xuelong Li.
\newblock {AquaOrbit}: Sim-to-real reinforcement learning for underwater target
  orbiting under intermittent visual feedback.
\newblock \emph{arXiv preprint arXiv:2609.24054}, 2026.

\end{thebibliography}
\end{document}